\ifdefined\XeTeXversion\else\pdfoutput=1\fi
\documentclass[conference]{IEEEtran}
\IEEEoverridecommandlockouts
\usepackage[T1]{fontenc}
\usepackage{balance}
\usepackage{cite}
\usepackage{amsmath,amssymb}
\usepackage{graphicx}
\usepackage{booktabs}
\usepackage{url}
\usepackage[hidelinks]{hyperref}
\usepackage{listings}
\begin{document}
\bstctlcite{IEEEexample:BSTcontrol}

\title{Agentic Program Discovery with Local LLMs\\
for Intermittent Spare-Part Demand Forecasting\thanks{This research has been funded by the
Federal Ministry of Education and Research of Germany and the state of North-Rhine
Westphalia as part of the Lamarr Institute for Machine Learning and Artificial
Intelligence.}}

\author{
\IEEEauthorblockN{Rafet Sifa\IEEEauthorrefmark{1}\IEEEauthorrefmark{2}\IEEEauthorrefmark{3},
Thiago Bell\IEEEauthorrefmark{2},
Tobias Deu\ss{}er\IEEEauthorrefmark{3} and
David Berghaus\IEEEauthorrefmark{1}\IEEEauthorrefmark{2}}
\IEEEauthorblockA{\IEEEauthorrefmark{1}Lamarr Institute for Machine Learning and Artificial Intelligence, Germany\\
\IEEEauthorrefmark{2}Fraunhofer IAIS, Sankt Augustin, Germany\\
\IEEEauthorrefmark{3}University of Bonn, Bonn, Germany\\
rafet.sifa@iais.fraunhofer.de, tdeusser@uni-bonn.de, david.berghaus@iais.fraunhofer.de}}

\maketitle

\begin{abstract}
We investigate whether an LLM agent, running on local hardware, can write the
forecasting rule for intermittent spare-part demand, where most items record no
demand in most months. On three real-world collections, covering spare parts for
Royal Air Force aircraft and two collections of automotive parts, the agent finds
short, readable programs that are competitive with Croston-type smoothing, an
intermittent state-space model, a Tweedie Gaussian process and a global neural
forecaster, at a fraction of their computational cost. We also find a problem
with the way forecasters are commonly compared on these collections. Recent work
averages a root scaled error item by item and under that average the in-sample
median, which has no fitted parameter, beats every fitted forecaster we ran,
including our programs. We therefore report two alternative aggregations of the same error that avoid this problem.
\end{abstract}


\section{Introduction}

Good spare-part forecasts prevent shortages while keeping the number of parts
held in stock to a minimum. Such forecasts are also hard to make, because most
parts are ordered rarely and their monthly histories are therefore long runs of
zeros with an occasional order in between \cite{boylan2010spare}.

Previous work has typically focused on two approaches. The first is smoothing
rules such as Croston's method \cite{croston1972}, its bias-corrected variant
\cite{syntetos2005sba} and the Teunter-Syntetos-Babai rule \cite{teunter2011tsb}.
They are cheap and store one or two numbers per item, but their form is fixed.
The second is fitted models, such as
intermittent state-space models \cite{svetunkov2023iets}, Gaussian processes
with a count likelihood \cite{damato2025tweediegp} and global neural networks
\cite{das2023tide,damato2026localglobal}. These are more flexible, but they
have to be refitted for every item at every forecast origin, or retrained on the
whole catalog.

We study a third approach, in which an LLM agent writes the forecasting rule.
The model proposes a short Python function, a harness runs it on historical data
and returns a score, which the model uses to propose the next version.
After a fixed number of iterations we keep the best program and deploy it on its
own. The model is not needed at prediction time and the deployed rule is a few
lines of NumPy that practitioners can inspect.

This setup has two properties that matter in practice, because spare-part demand
is commercially sensitive and often covered by contracts that restrict where it
may be processed. The model never sees the demand series, since its prompt
contains the task, its own earlier programs and their scores. The model also
runs on local hardware, which post-training quantization makes practical even on
commodity machines \cite{sparrenberg2025llamacpp}, so no data leaves the company.

During our investigation we also found that the standard metric on these
collections can rank very simple heuristics above every fitted method. Damato et
al. \cite{damato2025tweediegp} compute a root mean squared scaled error per item
and average it over items. Under this average, the in-sample median of each
history, which has no fitted parameter, beats every fitted method we ran. Section~\ref{sec:objective} shows
that this comes from the averaging, because many items have no demand in the
test window and the per-item root gives them too much weight. We keep the same
per-item error but aggregate it in two alternative ways fixed in advance and
tune every method that has a tuning step separately for each.

Our contributions are:
\begin{itemize}
\item An agentic loop in which a locally hosted LLM writes forecasting programs
for intermittent demand without access to the data.
\item A comparison with smoothing rules \cite{syntetos2005sba,teunter2011tsb}, a
state-space model \cite{svetunkov2023iets}, a Tweedie Gaussian process
\cite{damato2025tweediegp} and TiDE \cite{das2023tide} on 10{,}503 series, scored once on a sealed test horizon. An
oracle limited to one number per item improves on the historical mean by 11\,\%.
The Gaussian process captures 10.7\,\% of that range and the best programs
10.0\,\%. The programs need 0.35\,s and 0.08\,MiB for the whole catalog, the
Gaussian process nine hours and 126\,MiB.
\item An analysis of why averaging the scaled error per item, as in \cite{damato2025tweediegp}, ranks a rule without parameters first. On these collections the choice of aggregation
changes the ranking more than the choice of method.
\end{itemize}

\begin{figure*}[t]
\centering
\includegraphics[width=\textwidth]{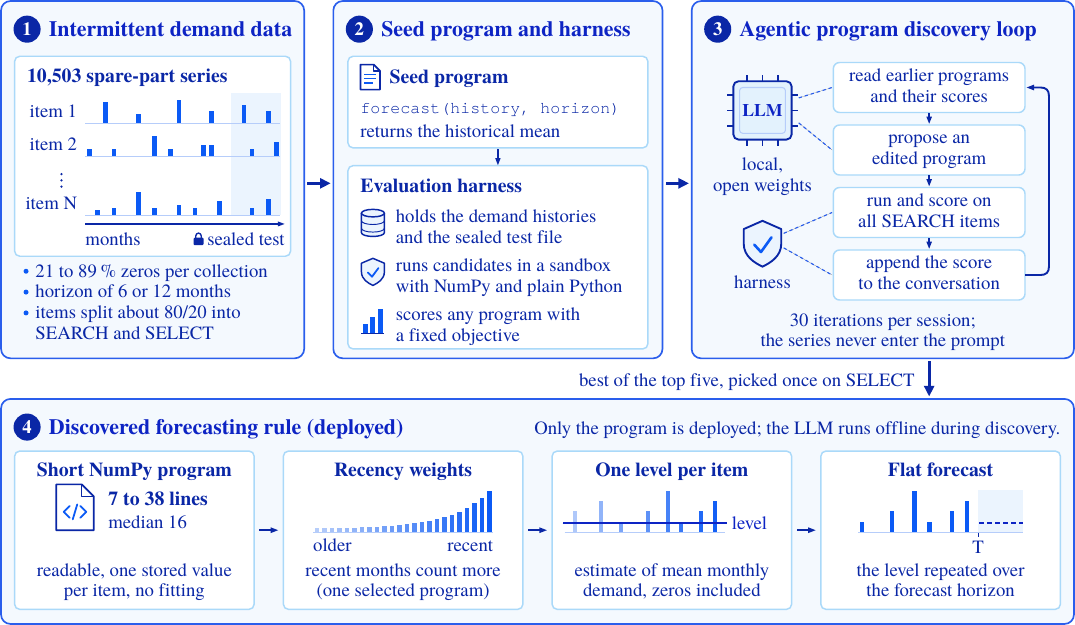}
\caption{Overview. The evaluation harness holds the demand histories (1) and
scores any candidate program against a fixed objective (2). A locally hosted
model reads its earlier programs and their scores, proposes an edit and
receives the new score (3), while the demand series never enter the prompt. The best
program is deployed on its own (4). It reduces each history to one estimate of
mean monthly demand and repeats that value across the horizon.}
\label{fig:overview}
\end{figure*}

\section{Related work}

\paragraph*{Intermittent demand}
Croston \cite{croston1972} splits a series into demand sizes and the intervals
between demands and smooths each separately. Syntetos and Boylan
\cite{syntetos2005sba} correct the bias of this estimator, Teunter, Syntetos and
Babai \cite{teunter2011tsb} replace the interval by a demand probability and
Svetunkov and Boylan \cite{svetunkov2023iets} give a state-space model whose
occurrence part is chosen per series. Damato, Azzimonti and Corani
\cite{damato2025tweediegp} combine a Gaussian process with a Tweedie likelihood,
which models both the many zeros and the heavy tail of demand sizes. We reuse
their code, data pipeline and scoring protocol. A follow-up study
\cite{damato2026localglobal} compares local and global models on the same data
and finds TiDE \cite{das2023tide}, a dense encoder-decoder without attention, to
be the strongest lightweight neural forecaster. Demand that is zero most of the
time also arises outside spare parts. In mobile free-to-play games only a small
fraction of players ever make a purchase, which earlier work addressed by
predicting both whether and how often a player buys with decision and
regression trees that yield rules a company can act on \cite{sifa2015purchase}.

\paragraph*{Accuracy measures}
Hyndman and Koehler \cite{hyndman2006accuracy} proposed scaled errors and showed
that percentage errors fail on series that contain zeros. Kolassa
\cite{kolassa2016count} pointed out that for count data several common measures
are minimized by forecasts other than the mean, so a method can score well while
forecasting the wrong quantity. Section~\ref{sec:objective} describes a related
problem that arises from how per-item errors are averaged.

\paragraph*{LLM program search}
Several recent systems let a language model propose programs and select among them by measured performance \cite{romeraparedes2024funsearch,liu2024eoh,novikov2025alphaevolve}. Two studies are closest to ours. EVIL \cite{evil2026arxiv,evil2026} evolves Python and NumPy programs for inference on event sequences and time series and finds single programs that work across datasets without retraining. On temporal point processes and Markov jump processes, these programs perform on par with or better than foundation inference models \cite{berghaus2026fimpp,berghaus2024fimmjp}, which are pretrained on synthetic data to infer a process in context and have also been built for stochastic and ordinary differential equations \cite{seifner2025fimsde,huebers2026fimode}. In \cite{berghaus2026anomaly}, a model repeatedly edits a single short NumPy program and finds strong, compact time-series anomaly detectors without training a network or using a GPU. We apply a loop of the same kind to intermittent demand forecasting, with one
conversation in which the model keeps editing a single program and sees all
earlier attempts with their scores. Unlike forecasting systems that keep a learned component at prediction time, such
as the retrieval of similar macroeconomic regimes for financial forecasting in
\cite{khanna2025historyrhymes}, the rule we deploy needs neither a model nor an index.

\section{Data and protocol}
\label{sec:data}

\begin{table}[t]
\centering
\caption{\normalfont The three monthly collections. RAF is demand for spare parts for Royal Air Force aircraft, Carparts for car spare parts and Auto for automotive parts. Zeros is the share of zero observations in the history.}
\label{tab:data}
\footnotesize
\begin{tabular}{@{}lrrrrr@{}}
\toprule
Collection & Series & Months & History $T$ & Horizon $H$ & Zeros \\
\midrule
RAF & 5{,}000 & 84 & 72 & 12 & 89\,\% \\
Carparts & 2{,}503 & 51 & 45 & 6 & 74\,\% \\
Auto & 3{,}000 & 24 & 18 & 6 & 21\,\% \\
\bottomrule
\end{tabular}
\end{table}

We use the three monthly collections of the Gaussian process study \cite{damato2025tweediegp} (Table~\ref{tab:data}), using the code they released. RAF and Auto come from the intermittent-datasets branch of GluonTS \cite{alexandrov2020gluonts} released by T\"urkmen et al.\ \cite{turkmen2021renewal} and Carparts from the \texttt{expsmooth} R package that accompanies \cite{hyndman2008expsmooth}. A series is kept if it has the expected
length, all observations before the test window are finite and nonnegative and
its total demand over the first $T$ months is positive. This reproduces the
published series counts exactly. For Auto we use the full 24-month series, as the Gaussian process experiments do. We do not use the training file that the repository's data notebook \cite{damato2025tweediegpcode} exports for Auto, because it drops the last twelve months instead of six.

Each item gives two forecasting cases. The development case forecasts months
$U+1$ to $T$ from the first $U = T - H$ months. The test case forecasts months
$T+1$ to $T+H$ from the first $T$ months. This is the setup of \cite{damato2025tweediegp}, which fits each method to $y[:T]$ and scores it on $y[T:T+H]$ for every series. Our test cases follow this setup on all three collections. The test values are stored in a sealed file that the
loader opens only during one scripted final evaluation, so discovery, tuning and
model selection cannot read them. An item whose supplied history is constant has scale $q_i = 0$ (Section~\ref{sec:objective}), so at every forecast origin we leave such items out of the scaled error, for every method. At the test origin this applies to two Carparts items.

For development we split the items about 80/20 into a SEARCH set and a SELECT
set. The split hashes the collection name, a fixed seed and the pre-test
history, so identical histories land in the same set and anyone can reproduce
the split from the data. The agent sees scores on SEARCH and the smoothing
parameters are tuned on SEARCH. SELECT only chooses among finished
candidates, each scored on it once and never shown to the agent. The original study has no such split because it does not select among candidates. On the test horizon every item is forecast.

\section{Evaluating intermittent forecasts}
\label{sec:objective}

\begin{table*}[t]
\centering
\caption{\normalfont Test accuracy under the three aggregations of Section~\ref{sec:objective}. Lower is better; the best value in each column is bold. Parameters are tuned and programs selected separately for each column. The first block contains naive rules without fitted parameters, and each discovered entry is the mean over three sessions. The last row is the oracle ceiling, the best constant forecast per item given the test window.}
\label{tab:objectives}
\footnotesize
\begin{tabular}{@{}lccc@{}}
\toprule
Method & Per-item \cite{damato2025tweediegp} & Pooled all-period & Horizon totals \\
\midrule
Zero forecast & 0.747 & 1.392 & 2.008 \\
In-sample median & \textbf{0.648} & 1.294 & 1.622 \\
Historical mean & 0.697 & 1.274 & 1.513 \\
Mean of nonzero demand & 1.559 & 1.871 & 4.167 \\
\midrule
Croston-SBA & 0.695 & 1.269 & 1.495 \\
TSB & 0.684 & 1.263 & 1.475 \\
iETS & 0.689 & 1.261 & 1.465 \\
TweedieGP & 0.679 & \textbf{1.259} & \textbf{1.445} \\
TiDE & 0.715 & 1.262 & 1.467 \\
\midrule
Discovered (gpt-oss-20b) & 0.662 & 1.260 & 1.494 \\
Discovered (DeepSeek-V4-Flash) & 0.674 & 1.266 & 1.476 \\
Discovered (Qwen3.5-35B-A3B) & 0.668 & 1.266 & 1.472 \\
Discovered (Gemma-4-E4B) & 0.683 & 1.266 & 1.493 \\
\midrule
Oracle constant (ceiling) & 0.550 & 1.134 & 0.000 \\
\bottomrule
\end{tabular}
\end{table*}

\subsection{Per-item aggregation}

For a history of length $u$, the scale of item $i$ is computed from that history
alone,
\[
q_i(u)=\frac{1}{u-1}\sum_{t=2}^{u}\left(y_{it}-y_{i,t-1}\right)^2 ,
\]
and the error of item $i$ over the horizon is
\[
\mathrm{RMSSE}_i=\sqrt{\frac{\mathrm{MSE}_i}{q_i(u)}},
\]
\[
\mathrm{MSE}_i=\frac{1}{H}\sum_{k=1}^{H}\left(\hat y_{i,u+k}-y_{i,u+k}\right)^2 .
\]
This is the root mean squared scaled error of Hyndman and Koehler \cite{hyndman2006accuracy}; a weighted version of it was the accuracy measure of the M5 competition \cite{makridakis2022m5}. Following Damato et al. \cite{damato2025tweediegp}, we compute $\mathrm{RMSSE}_i$ for each series and average it within each collection. We additionally average the scores of the three collections with equal weight. We call this the \emph{per-item} aggregation.

This average is misleading on sparse data, because on RAF and Carparts 19\,\%
and 30\,\% of the items have no demand at all in the development target window. For such
an item a zero forecast has an error of exactly zero. For a fixed target window
the root is monotone in $\mathrm{MSE}_i$, so it does not change an item's best
forecast, but it changes how items are weighted against each other. Before the
window is observed, it also pulls each item's optimum toward the median.
Since the root is concave, it shrinks the loss on items with demand relative to
the gain on items without demand. As a result, the in-sample median beats every
fitted forecaster and every program found by a search against this objective
(Table~\ref{tab:objectives}, first column). On RAF, where 89\,\% of the history
values are zero, the median is zero for every item.

Splitting the effect by item group confirms this, since on development cases
replacing the historical mean by the median raises the per-item aggregation by
0.024 on the items with demand and lowers it by 0.041 on the empty items, so the
median comes out ahead. Under the two aggregations below the loss on items with demand
dominates, for example 0.094 against 0.013 for the pooled error.

\subsection{Two aggregations}

We keep the per-item quantity $\mathrm{MSE}_i/q_i$ and propose two alternative ways to aggregate it. The \emph{pooled} error takes the root once per collection,
\[
\sqrt{\frac{1}{n_c}\sum_{i \in c} \frac{\mathrm{MSE}_i}{q_i}} ,
\]
and then averages the three collections with equal weight, as above. Each item's term
is minimized by the mean of its target window. The \emph{horizon totals} error applies the same scale to the
error in total demand over the horizon: it is the pooled error with
$\mathrm{MSE}_i$ replaced by $\bigl(\sum_{k=1}^{H}(\hat y_{i,u+k}-y_{i,u+k})\bigr)^2/H$,
where dividing by $H$ keeps the six- and twelve-month horizons comparable. An inventory policy uses this total
between replenishments.

Every method with a tuning step is tuned separately for each aggregation and
the naive rules are reported under both.

\subsection{Floor and ceiling}

To show how much room for improvement there is, we use the historical mean as a
floor and, as a ceiling, an oracle that knows the test window but may only
forecast one constant per item. Under the pooled error the
best such constant is the item's mean over the window, which still leaves an
error because the error is scored at every lead time. Under horizon totals the
oracle matches the total exactly, so its error is zero.

Under horizon totals no method can beat the oracle. Under the pooled error it
bounds every constant forecast, including the smoothing rules, the state-space
model and the programs. The Gaussian process and TiDE could in principle beat it,
but their coefficient of variation across the test horizon is below 0.1. The last row of Table~\ref{tab:objectives} gives the ceiling.

\section{Agentic program discovery}

\subsection{Candidate programs}

A candidate is a Python file that defines \texttt{forecast(history, horizon)}
and returns a finite, nonnegative vector of length \texttt{horizon}. The runner
calls it separately for each item with a read-only one-dimensional history, so a
program never sees the collection or any other item. Candidates may use NumPy
and plain Python within a limit on lines and bytes. They may not fit an
estimator, run an optimizer, draw random numbers, keep state between items or
access files, the network or interpreter internals.

\subsection{Sandbox}

Since generated code cannot be trusted, each candidate runs in a fresh
interpreter with an empty environment inside an unprivileged network namespace,
with limits on memory, CPU time and process creation. Builtins are restricted and an import
hook admits only the two permitted modules. A static check
of the syntax tree comes on top of this. A proposal is rejected as a whole if
any item raises an exception or returns the wrong shape, a non-finite value or a
negative value, so a program cannot score well by handling only the easy items.

Hidden state between items and nondeterminism cannot be detected statically.
We catch both by re-running every accepted candidate on a shuffled subset of
items and requiring identical forecasts.

\subsection{Search loop}

Each session is one continuous conversation whose first message gives the task,
the objective, the restrictions and the historical mean as the seed program.
This message does not describe what a good rule looks like, names no statistic
other than the mean and reports no score other than the seed's. The harness
scores every program the model proposes on all SEARCH items and appends the
score to the conversation before the model proposes the next one.

Apart from the rejection of invalid programs there is no acceptance rule, so a valid attempt stays in the conversation whether or not it improves the score and the procedure is not hill climbing on the current best. The conversation outgrows the context window long before the
iteration budget is used up. We then shorten older exchanges to their score and
the change the model said it made, keep the best program so far in full and
keep as many recent exchanges verbatim as fit. The prompt is measured after
assembly and never exceeds the budget.

\begin{figure}[t]
\centering
\includegraphics[width=\columnwidth]{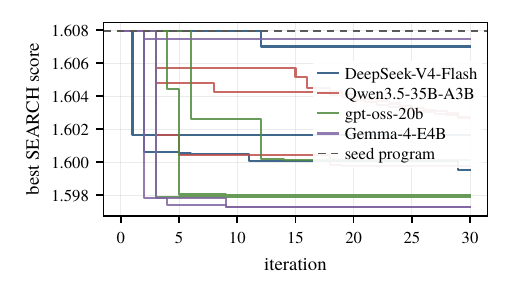}
\caption{Best SEARCH score so far in each of the twelve sessions run against the
pooled error. The dashed line is the seed program. Most of the improvement
happens in the first third of a session and the four models end at similar
scores.}
\label{fig:search}
\end{figure}

At the end of a session, the five best distinct valid programs on SEARCH, the
seed included, are scored once on SELECT and the best of them is frozen.
Figure~\ref{fig:search} shows how the sessions progress.

\section{Experimental setup}

\subsection{Baselines}

We rerun every baseline on our data snapshot. Croston-SBA \cite{syntetos2005sba} has one smoothing parameter and TSB \cite{teunter2011tsb} two, one for the demand size and one for the demand probability. We tune them on SEARCH and choose on SELECT per collection. Both follow StatsForecast \cite{garza2022statsforecast}. The library fixes the Croston-SBA parameter at 0.1, so we reimplemented it. At 0.1 our version gives the same forecasts as the library.
For the state-space model iETS \cite{svetunkov2023iets} we use the call to the \texttt{smooth} R package \cite{svetunkov2024smooth} from the code of \cite{damato2025tweediegp}, with automatic occurrence selection and a mean forecast. The Gaussian process TweedieGP \cite{damato2025tweediegp} uses the released local model, likelihood and defaults. We add an adapter that skips the scenario sampling and
returns point forecasts identical to those of the original function.

For the neural baseline we use the GluonTS \cite{alexandrov2020gluonts} implementation of TiDE \cite{das2023tide} and give it only the history. The seven calendar features it adds by default are set to
constants, so the network cannot learn from a series' start date, while the
categorical feature is a single constant. Each context is scaled by its mean
positive demand. Both output heads rescale their parameters instead of the
target, which keeps counts on their support and avoids the Jacobian term that an
affine transform would apply to the point mass at zero. We train one global
model per collection on SEARCH, score ten combinations of output head and
checkpoint on SELECT and refit the best on all items.

To check our pipeline, we compared our TweedieGP and iETS scores under the
per-item aggregation with the values published in \cite{damato2025tweediegp}.
On all three collections they agree to within 0.007 for TweedieGP and 0.033 for
iETS. All results reported in this paper come from our own runs.

\subsection{Models and budget}

Four open-weight models, all served on our own hardware, propose programs:
DeepSeek-V4-Flash \cite{deepseek2026v4}, Qwen3.5-35B-A3B \cite{qwen2026qwen35}, gpt-oss-20b \cite{openai2025gptoss} and Gemma-4-E4B \cite{gemma2026gemma4}. Compact models have been shown to handle
other narrow tasks on device, such as critical error detection in machine
translation \cite{chopra2025howsmall}, so the smallest of the four tests whether
this carries over to program search. Sampling
settings follow each model card's recommendations for coding. The context is
16k tokens and the generation budget 8k tokens, including any reasoning; only
the final answer is parsed. Each model runs three sessions of thirty iterations
against each of the three objectives in Table~\ref{tab:objectives}, which gives
ninety proposals per model and objective and 1{,}080 in total. 

\section{Results}

\begin{table}[t]
\centering
\caption{\normalfont Cost of producing the test forecasts for all 10{,}503 items on one CPU thread. iETS and TweedieGP fit each item when forecasting, so they have no separate prediction time. Artifact is the size of the complete deployed state.}
\label{tab:cost}
\footnotesize
\begin{tabular}{@{}lrrr@{}}
\toprule
Method & Fit (s) & Predict (s) & Artifact (MiB) \\
\midrule
Croston-SBA & 0.2 & 0.215 & \textbf{0.08} \\
TSB & 0.2 & 0.190 & \textbf{0.08} \\
iETS & 1,424.7 & n/a & n/a \\
TweedieGP & 32,122.2 & n/a & 126.14 \\
TiDE & 105.0 & \textbf{0.154} & 0.74 \\
Discovered program & \textbf{0.0} & 0.352 & \textbf{0.08} \\
\bottomrule
\end{tabular}
\end{table}

\subsection{Accuracy}

Table~\ref{tab:objectives} gives the test results under all three aggregations.
Within each column, the smoothing parameters, the TiDE checkpoint and the
discovered programs were chosen against that column's objective. Programs
selected under one objective do poorly under another, which is why each column
has its own selection. Each discovered entry is the mean over the model's three sessions; under the pooled error the standard deviation across sessions is at most 0.006.

The room for improvement is small. Under the pooled error the oracle scores
1.134 and the historical mean 1.274, so no method that forecasts one constant per
item can remove more than 11\,\% of the error. All methods in the table forecast
such constants. The Gaussian process captures 10.7\,\% of this range and the
best discovered programs 10.0\,\%.

Among the naive rules, only the historical mean is hard to beat. The zero
forecast is 9\,\% worse, the in-sample median 2\,\% worse and the mean of the
nonzero demands 47\,\% worse. The historical mean is the
naive rule that targets squared error. Under both of our aggregations the naive
rules trail the fitted methods, unlike under the per-item aggregation.

The fitted methods lie in a narrow band and the discovered programs lie inside
it. Under the pooled error, the programs of gpt-oss-20b come second overall,
0.001 behind the Gaussian process. Under horizon totals the programs are slightly
behind the best fitted methods.

The differences come almost entirely from items with regular demand. Split by
the Syntetos-Boylan-Croston demand classes \cite{syntetos2005categorization}, the
best method improves on the historical mean by about 0.2 on the smooth and
erratic items, where TiDE is best. On the intermittent and lumpy items, which make
up 78\,\% of the catalog, all fitted methods and programs lie within 0.02 of
each other.

\subsection{Uncertainty}

\begin{table}[t]
\centering
\caption{\normalfont Paired bootstrap (1{,}000 resamples) of each model's discovered programs against TweedieGP. $\Delta$ is the mean of the bootstrap differences in error, with its 95\,\% interval; negative values favour the programs. Wins is the share of resamples in which the programs are ahead.}
\label{tab:boot}
\scriptsize
\setlength{\tabcolsep}{3pt}
\begin{tabular}{@{}lcc@{}}
\toprule
Model & $\Delta$ \,[95\,\%] & Wins \\
\midrule
\multicolumn{3}{@{}l}{\emph{Pooled all-period}} \\
gpt-oss-20b & $+0.001$ $[-0.003,+0.006]$ & 39\,\% \\
DeepSeek-V4-Flash & $+0.007$ $[+0.001,+0.014]$ & 1\,\% \\
Qwen3.5-35B-A3B & $+0.007$ $[+0.002,+0.014]$ & 1\,\% \\
Gemma-4-E4B & $+0.007$ $[+0.001,+0.014]$ & 1\,\% \\
\midrule
\multicolumn{3}{@{}l}{\emph{Horizon totals}} \\
gpt-oss-20b & $+0.047$ $[+0.019,+0.083]$ & 0\,\% \\
DeepSeek-V4-Flash & $+0.031$ $[+0.016,+0.049]$ & 0\,\% \\
Qwen3.5-35B-A3B & $+0.026$ $[+0.001,+0.059]$ & 2\,\% \\
Gemma-4-E4B & $+0.047$ $[+0.021,+0.080]$ & 0\,\% \\
\bottomrule
\end{tabular}
\end{table}

Table~\ref{tab:boot} compares each model's programs with TweedieGP in a paired bootstrap \cite{efron1979bootstrap}. We fixed TweedieGP as the comparator in advance because it is the
method whose code and protocol we reuse; choosing the comparator after seeing
the test results would bias the comparison. We report all four models. Resamples are shared by the two methods in each comparison and drawn within each collection over groups of items with identical pre-test histories, each group entering with all its items. Each method's score is the mean over its three sessions, so the intervals reflect the sampling of items, not the variation between sessions.

Under the pooled error, the bootstrap detects no difference between gpt-oss-20b and TweedieGP. Its
interval contains zero and its programs are ahead in 39\,\% of resamples. The
other three models are behind, with intervals that exclude zero, by less than
0.01. Under horizon totals all four are behind. The programs are therefore a
credible alternative to the Gaussian process, but they are not better under
either aggregation.

\subsection{What the programs compute}

The 24 programs selected under our two aggregations (four models, three sessions, two objectives) have between seven and 38 lines of code, with a median
of 16 lines, or 34 including the comments the models write. All of them reduce
the history to one estimate of mean monthly demand and repeat it across the
horizon but differ in how they weight the past. Figure~\ref{fig:program} shows
one of them. The other two sessions of the same model both produced a plain
exponentially weighted mean over ten months, once written with a decay of $0.9$
per month and once as $\exp(-0.1)$. Their scores differ by less than
$5\times10^{-5}$. The remaining programs mix the overall mean with the mean of a
recent window, with weights between 0.2 and 0.8.

Eleven programs compute the demand frequency and the mean demand size
separately, as Croston's method does \cite{croston1972}. Ten of them multiply the two or divide the
size by the mean interval between demands, which gives the same per-month
level that the other programs compute directly. In the eleventh, the frequency
only controls how strongly the estimate is pulled toward the historical mean.

\begin{figure}[t]
\begin{lstlisting}[language=Python]
import numpy as np

def forecast(history, horizon):
    hist = np.asarray(history, dtype=np.float64)
    n = hist.size
    if n == 0:
        return np.zeros(horizon, dtype=np.float64)
    weights = np.exp(-0.2 * np.arange(n - 1, -1, -1))
    ewma = np.sum(weights * hist) / np.sum(weights)
    val = 0.7 * ewma + 0.3 * hist.mean()
    return np.full(horizon, max(0.0, val), dtype=np.float64)
\end{lstlisting}
\caption{A program selected by gpt-oss-20b under the pooled error, with comments
and four unreachable guards removed. A month of age $a$ gets weight
$0.7\exp(-0.2a)/Z+0.3/u$. This is an exponentially weighted mean of the whole
history, zeros included, whose weights decay toward a floor instead of to zero,
so older months keep a small fixed share.}
\label{fig:program}
\end{figure}

The programs are recency-weighted level estimates, the same idea that underlies exponential smoothing \cite{gardner2006exponential}. The search finds a good combination of known
ingredients and sets its constants from measured performance.

\subsection{Cost}

Table~\ref{tab:cost} lists the cost of producing the test forecasts. A deployed
program needs no fitting. It computes its level from the history when called,
which Table~\ref{tab:cost} counts as prediction, and forecasts the whole catalog
in a fraction of a second on one thread. The
Gaussian process needs almost nine hours to fit every item at every origin
and its deployed state is about 1{,}600 times that of a program. TiDE is fast at
prediction time but has to be retrained and deployed as a network.

The program approach adds the cost of discovery, which is paid once and offline.
Ninety iterations took between seven and 36 minutes per model and objective,
including generation and scoring. The spread mostly reflects how long each
model reasons before answering. Discovery for one objective with all four models
took under two hours.

\section{Limitations}
\label{sec:limits}

The comparison rests on three collections and one test horizon, with a
bootstrap that resamples items rather than future periods. The programs were
searched on the earlier months of the SEARCH items, so we repeated the test
evaluation on the SELECT items alone. Because a few items carry much of the
squared error, we also dropped the largest 0.1\,\% and 1\,\% of per-item terms.
The level of the error changes between these variants, but in all of them
TweedieGP and the best discovered program stay within a few thousandths of each
other and both beat the historical mean. Which of the two is ahead depends on
the variant, so we do not read their difference as a ranking.

Mean monthly demand is lower in the test window than in the history on all three
collections. On RAF and Carparts it falls steadily; on Auto it rises into the
development window and then falls. A rule that forecasts slightly below the
historical level is therefore rewarded for a reason unrelated to intermittency,
so part of the difference between methods reflects how much each one shrinks
its forecast. On a collection with rising demand this advantage would reverse.

Thirty iterations make a short session, but most of the gain comes in the
first third (Figure~\ref{fig:search}), which suggests that more iterations would
not change the ranking, though we have not tested this. The 16k-token context
is also small, so older attempts are shortened after the first iterations.

The two aggregations are a design choice, fixed in advance, but other choices
are defensible. Although the models run locally, they were pretrained on public data that may
include these collections, the same leakage risk that led Schneider et al.\
\cite{schneider2025churn} to evaluate LLMs on a self-compiled dataset, so a test
on non-public demand data would be the natural next check. The TiDE results
are our own rerun, not a reproduction of a published number. Finally, we do not
measure inventory outcomes, so we cannot say whether a low scaled squared error
leads to the right order quantities.

\section{Conclusion}

A small open-weight model, run locally and only offline, writes forecasting
rules of seven to 38 lines for intermittent spare-part demand. Under both
aggregations we report, these rules are competitive with a Tweedie Gaussian
process, an intermittent state-space model and a global neural forecaster. For one of the four models the bootstrap detects no difference from the Gaussian process under the pooled error, the others are within 0.01 and on horizon totals all four are slightly
behind. The rules store one value per item, need no model at prediction time
and are produced without the demand series ever entering a prompt.

The rules are recency-weighted level estimates that contain no new forecasting
idea, so an analyst who studied the objective could have written something
similar. The loop finds the right combination and constants for a given
objective in well under an hour per model, while the resulting rule costs
several orders of magnitude less to run than the Gaussian process or the
state-space model.

We expect the evaluation result to matter beyond this study, because a rule
with no fitted parameter ranks above every fitted forecaster we ran when a root
scaled error is averaged item by item on these collections. Under a pooled
aggregation the remaining differences come from the minority of items that are
not strongly intermittent. A few naive rules in such comparisons would
have shown both effects at little cost.

\balance
\scriptsize
\renewcommand{\IEEEbibitemsep}{0pt plus 0.5pt}
\bibliographystyle{IEEEtran}
\bibliography{references}

\end{document}